\documentclass[10pt,twocolumn,letterpaper]{article}

\usepackage[pagenumbers]{paperstyle}

\usepackage{cuted}
\usepackage{colortbl}
\usepackage{multirow}
\usepackage{tikz}
\usetikzlibrary{arrows.meta,positioning}

\usepackage{microtype}

\usepackage{float}
\usepackage{tcolorbox}

\definecolor{linkblue}{rgb}{0.21,0.49,0.74}
\usepackage[pagebackref,breaklinks,colorlinks,allcolors=linkblue]{hyperref}

\title{RenderWeave: Toward Texture-Free Games through Object-Centric Neural Rendering}

\author{Ramin Nakhli \quad Antoine Mercier \quad Mahesh Reddy \quad Ruan Erasmus\\
Fatih Porikli \quad Guillaume Berger\\[4pt]
Qualcomm AI Research\textsuperscript{$\ddagger$}}

\begin{document}
\maketitle
\begingroup
\renewcommand{\thefootnote}{\fnsymbol{footnote}}
\footnotetext[3]{Qualcomm AI Research is an initiative of Qualcomm Technologies, Inc.}
\endgroup
\begin{strip}
    \centering
    \includegraphics[width=\textwidth]{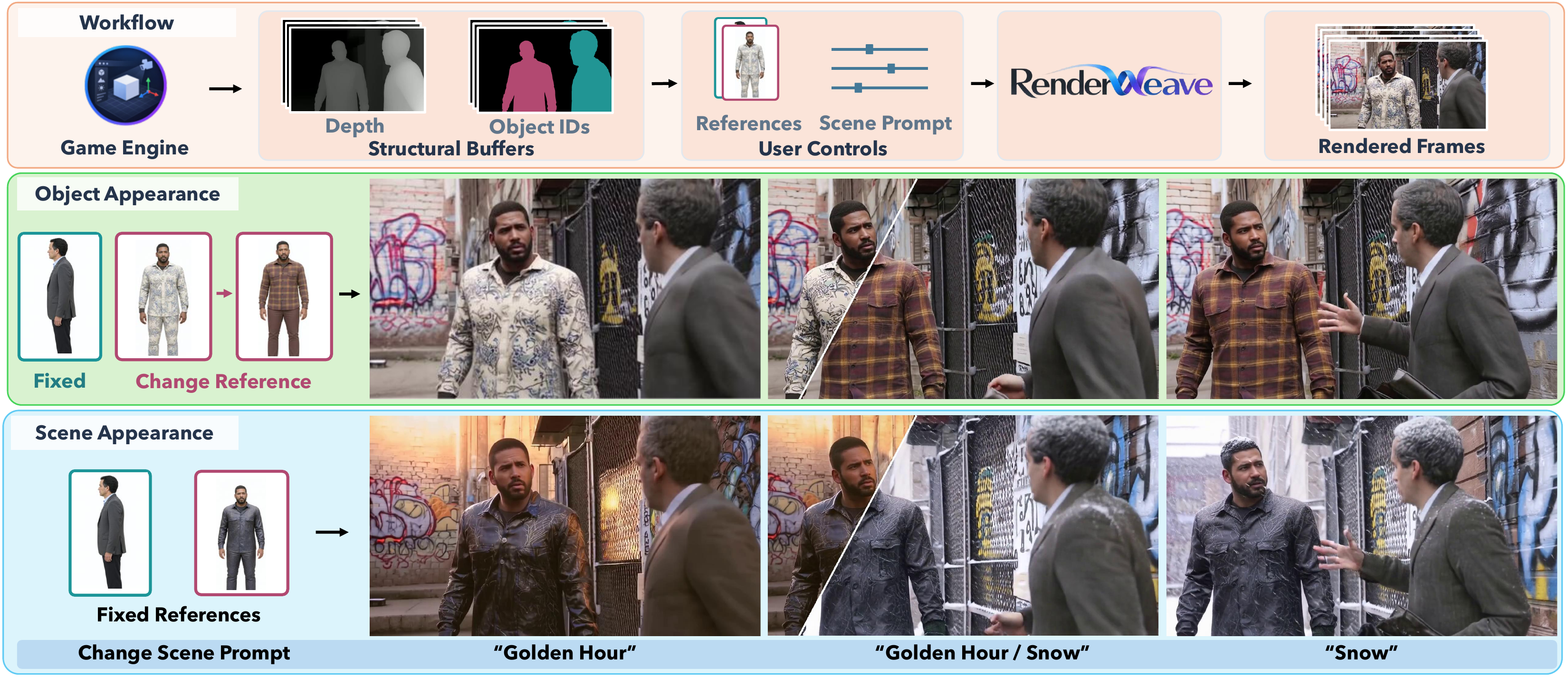}
    \captionsetup{hypcap=false}
    \captionof{figure}{\textbf{Object-centric neural rendering.}
    RenderWeave jointly renders referenced objects from engine depth and object IDs.
    Changing the left character's reference updates its appearance while preserving
    the right character's assigned look. With references fixed, RenderWeave
    applies prompted lighting and weather to the conditioned objects, adding
    golden-hour highlights and snow particles absent from the references.}
    \captionsetup{hypcap=true}
    \label{fig:teaser}
\end{strip}

\begin{abstract}
Game objects conventionally get their appearance from textures and materials
that must be authored separately for every object.
We investigate a step toward texture-free games with RenderWeave,
a neural renderer that combines per-object visual references with engine
depth, object-ID masks, and a scene prompt to synthesize RGB frames.
Our object-routed attention and canvas guidance associate each object with its
reference, while reference consistency training encourages correct-reference
use and discourages changes outside conditioned objects. RenderWeave
jointly renders referenced characters, props, and architectural surfaces,
supporting dense scene-wide conditioning.
We also introduce RenderWeave Worlds, an Unreal Engine benchmark pairing
references with directly exported depth and object-ID buffers in
Character, Scene, and Scene-Cut settings.
Across four multi-object settings, RenderWeave achieves the highest average
composite score among evaluated baselines and the highest object fidelity in all
four settings. Selective reference changes and lighting/weather
variations illustrate object appearance control integrated with scene-wide
conditions absent from the references.
\end{abstract}

\section{Introduction}
\label{sec:intro}

A game's visual identity is traditionally encoded in UV-mapped textures and
material parameters. Artists translate photographs, sketches, and concept art
into these appearance assets, which the renderer combines with geometry,
lighting, animation, and camera motion. These assets must be authored and
maintained, so changing an object's look means revisiting them even when its geometry and
motion remain unchanged.

We investigate a step toward texture-free games, where artists assign visual
references to persistent object identities. A neural renderer combines the
assigned visual references with engine-provided structural conditions to
render the scene's frames, with each object following its reference, while
the engine retains control over geometry, animation, visibility, and camera
motion. This interface could shorten the path
from concept art to rendered content, simplify appearance iteration, and reduce
reliance on collections of authored texture assets.

Advances in generative models and editors make this increasingly possible
through appearance and texture transfer from visual
references~\cite{vace,imagedit,refacade,omnivcus}.
In a conventional game pipeline, however, RGB-based editors require rendered
input frames whose appearance already relies on authored textures and materials.
Generative renderers bring appearance synthesis closer to the engine by
conditioning on structural buffers or geometric
representations~\cite{diffusionrenderer,dar,magpie},
but generally emphasize scene-level appearance control. Moving toward
texture-free games calls for combining this structure-conditioned rendering
with independently assigned object references.

A key challenge of this interface is jointly conditioning multiple objects on distinct references
while maintaining their individual appearances as they move, overlap, or leave
and re-enter view, and across scene cuts.
Changing one object's reference should update only that object and leave the
others unchanged. The rendered objects must also remain coherent with
scene-wide lighting and weather absent from the references.
Structural conditioning specifies layout and motion, but does not determine
which reference belongs to each object or how its appearance adapts to the scene.

To address these challenges, we introduce \emph{RenderWeave}, an object-centric
neural renderer that jointly renders multiple reference-conditioned objects
in one inference pass from depth, object-ID masks, per-object reference images,
and a global scene prompt. Our object-routed attention lets each object's tokens
retrieve features from its assigned reference image, complemented by canvas
guidance in image space. We further propose reference consistency training,
which encourages reliance on the correct reference while discouraging unintended changes
outside conditioned objects.

Evaluating such a rendering interface requires benchmarks that extend beyond
single-subject and sparse conditioning settings.
To this end, we introduce \emph{RenderWeave Worlds}, an Unreal Engine
benchmark pairing exported depth and object-ID buffers with references in
\emph{Character}, \emph{Scene}, and \emph{Scene-Cut} settings, spanning
characters, dense scene conditioning (e.g., props), and camera cuts.

Across four multi-object settings, RenderWeave achieves the highest average composite
score among evaluated baselines and the highest object fidelity in all four
settings. Prompted lighting and weather variations further show
referenced objects integrating scene conditions absent from their references.
Our contributions are:
\begin{itemize}
    \item \textbf{RenderWeave}, an object-centric neural renderer combining routed
    attention and canvas guidance to jointly render objects from independently
    assigned references, including dense scene-wide conditioning.
    \item A \textbf{reference consistency objective} that encourages correct
    object-reference associations and discourages unintended appearance changes
    elsewhere in the scene.
    \item \textbf{RenderWeave Worlds}, an Unreal Engine benchmark with directly exported
    depth and object-ID buffers for character, dense scene, and scene-cut
    reference-guided rendering.
\end{itemize}

\section{Related Work}
\label{sec:related-work}
\begin{figure*}[t]
    \centering
    \includegraphics[width=\textwidth]{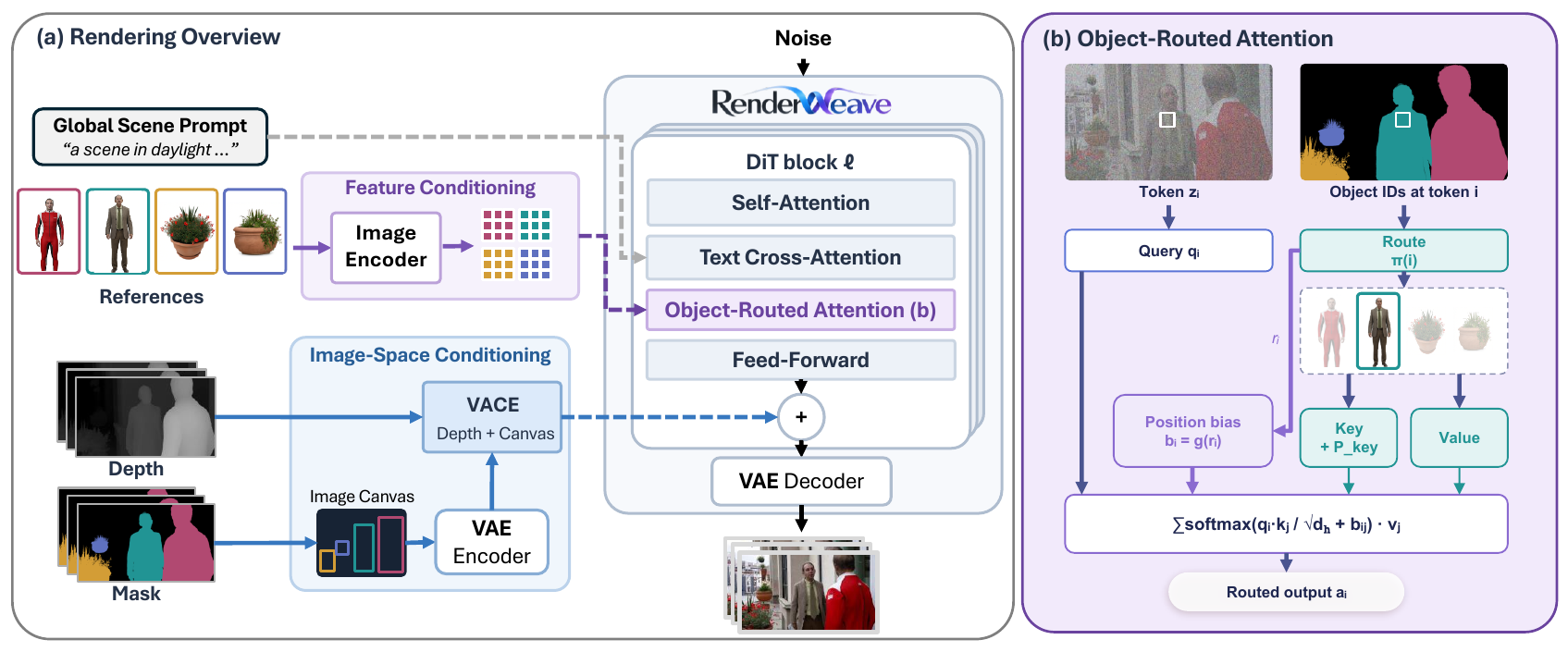}
    \caption{\textbf{Object-centric neural rendering with independently referenced appearances.} 
    (a) Depth specifies structure, object-ID masks define object assignment, references specify object appearances,
    and the scene prompt specifies lighting and context. Routed attention retrieves assigned
    reference features, and the canvas provides complementary image details.
    (b) Each spatiotemporal object token attends only to that object's reference,
    while position encoding guides retrieval from the reference feature patches.}
    \label{fig:method-overview}
\end{figure*}

\paragraph{Reference-Guided Video Editing.}
Reference-guided video editing uses multimodal conditioning and multi-reference
reasoning for appearance control~\cite{vace,rebind,omnixref,tide,mive}.
Localized subject editing and motion transfer use masks or trajectories
to control changes while preserving source content \cite{dreamswapv,videoanydoor,refacade,easyv2v,rart}.
Other methods propagate modified keyframes through scene dynamics
\cite{videopainter,loraedit,ffp300k,editverse,videocof}, while broader frameworks
extend visual conditioning through large-scale training
\cite{loomvideo,refvideo6m,vicedit,editstream,stablev2v,imagedit,kiwiedit,liveditor,omnivideo2}. 
In a game workflow, these editors must operate on already shaded RGB videos. Our approach instead
renders from depth and object-ID masks, associating selected objects with
distinct visual references under supplied scene structure.

\paragraph{Generative Rendering.}
Generative renderers synthesize appearance from explicit scene structure.
G-buffer-based methods study forward rendering, inverse rendering, and temporal
synthesis~\cite{diffusionrenderer,framediffuser,rgbxnext,generativeworldrenderer,dags},
while simulator-conditioned models use geometric and material buffers or
interaction-specific controls~\cite{neuralsrender,pam}. Richer geometric
representations offer another route: Diffusion as Shader~\cite{diffusionasshader}
uses persistent 3D tracking, and DAR~\cite{dar} combines animated meshes and
camera motion with a scene-level reference. Coarse-proxy renderers instead generate 
appearance from engine-produced white-box frames, blockouts, or semantic
representations~\cite{magpie,coarse2real,coarse2realsharp,anygamerenderer,edenlive,matrixgame4,codeworldmodel,solarrenderer}.
These methods generally emphasize scene-wide appearance guidance, while our method integrates
scene structure with independent visual-reference guidance for objects.

\paragraph{Structure-Conditioned Video Customization.}
OmniVCus~\cite{omnivcus}, DreamVideo-Omni~\cite{dreamvideoomni}, MMControl~\cite{mmcontrol}, and Tri-Prompting~\cite{triprompting}
combine subject references with conditions such as depth, masks, poses, or motion to jointly control 
identity and scene structure.
Concurrent with our work, Wizard~\cite{wizard} uses geometric
and skeletal proxies with character-masked reference attention to associate references 
with target characters. In contrast, our approach relies on depth and object-ID masks, extending 
appearance control to selected scene objects beyond characters, while
our reference consistency training improves localized appearance preservation.

\section{Method}
\label{sec:method}

\subsection{Overview}
RenderWeave decouples object appearance from scene structure: depth provides
geometric conditioning, object-ID masks associate scene regions with selected
objects, and visual references specify their appearances. Over $T$ frames,
let the depth sequence be $D_{1:T}$ and the object-ID masks be $M_{1:T}$ for
$K$ selected objects. Reference $R_k$ specifies object $k$'s appearance,
while a global caption $c$ supplies
lighting, weather, and scene context for the rendered RGB sequence $X_{1:T}$.
Mask value $M_t(p)=k$ identifies object $k$ at pixel $p$, with zero denoting
regions outside selected objects.

We build on Wan2.1-VACE~\cite{wan,vace}, whose control branch supplies
structural conditioning. To combine this structure with independently specified
object appearances, object-routed attention retrieves spatial features only
from each object's assigned reference. To strengthen appearance fidelity beyond this
feature-based guidance, an object canvas also supplies the reference's image
content at the object's projected location (\cref{fig:method-overview}).
Training reinforces this conditioning: sanitized captions leave object
appearance to the references, while reference consistency training
encourages their use within selected objects and discourages changes elsewhere.

\subsection{Reference and Structural Conditioning}
\paragraph{Object-Routed Reference Attention.}
To retain local reference appearance details, such as clothing patterns, we encode
$R_k$ as $P$ spatial patch features
$\mathbf{E}_k\in\mathbb{R}^{P\times d_r}$ and use a shared projector
$\mathbf{H}_k=\psi(\mathbf{E}_k)\in\mathbb{R}^{P\times d}$ to match the
transformer dimension $d$. This preserves the reference's spatial layout
for subsequent appearance retrieval.

These features describe each reference but do not specify which scene object
should use it. We establish that association by downsampling the object-ID
masks to the spatiotemporal token grid, defining the assignment
$\pi(i)=\widetilde{M}^{\mathrm{tok}}(i)$. Decoupled cross-attention~\cite{ipadapter}
then restricts each selected token to that object's reference features.
At conditioned block $\ell$, a selected token $\mathbf{z}_i^\ell$ with
$\pi(i)=k$ supplies the query, and $\mathbf{H}_k$ supplies the keys and values
for an attention head of dimension $d_h$:
\begin{equation}
    \begin{gathered}
        \mathbf{q}_i^\ell = \mathcal{Q}^\ell(\mathbf{z}_i^\ell),\quad
        \mathbf{V}_k^\ell = \mathcal{V}_{\mathrm{ref}}^\ell(\mathbf{H}_k),\\
        \mathbf{K}_k^\ell = \mathcal{K}_{\mathrm{ref}}^\ell(\mathbf{H}_k)+\mathbf{P}_{\mathrm{key}}.
    \end{gathered}
    \label{eq:routed-projections}
\end{equation}
Here, $\mathcal{Q}^{\ell}$, $\mathcal{K}_{\mathrm{ref}}^{\ell}$, and
$\mathcal{V}_{\mathrm{ref}}^{\ell}$ are learned projections;
$\mathbf{P}_{\mathrm{key}}$ is a learnable parameter, encoding reference-grid positions.

Routing selects the reference; positional binding guides retrieval of its
local details as the object's projected shape and location change. We express
token position $\mathbf{r}_i$ relative to the frame-wise object's mask center, normalized by
its width and height. An MLP produces one bias per reference patch,
$\mathbf{b}_i=g(\mathbf{r}_i)\in\mathbb{R}^{P}$, complementing content matching
with additive spatial guidance~\cite{swin}. For key/value rows
$\mathbf{k}_{k,j}^\ell$ and $\mathbf{v}_{k,j}^\ell$, routed attention is
\begin{equation}
    \begin{aligned}
        \alpha_{ij}^\ell &= \operatorname{softmax}_{j\in\{1,\ldots,P\}}
        \left(\frac{(\mathbf{q}_i^\ell)^{\top}\mathbf{k}_{k,j}^\ell}{\sqrt{d_h}}+b_{ij}\right),\\
        \mathbf{a}_i^\ell &= \sum_{j=1}^{P}\alpha_{ij}^\ell \mathbf{v}_{k,j}^\ell.
    \end{aligned}
    \label{eq:routed-attention}
\end{equation}
The routed attention output is added as a residual to the backbone's
cross-attention output.

\paragraph{Object Canvas.}
Routed attention delivers the assigned appearance through encoded features.
To strengthen object fidelity, we complement this retrieval with image-content
guidance at the object's projected location. Inspired by MAGREF's
region-aware conditioning~\cite{magref}, we resize each
$R_k$ into its object's frame-wise bounding box on a black canvas $C_t$.
Its VAE encoding and a binary occupancy mask $B_t$ are concatenated
channel-wise with depth for VACE's control branch~\cite{vace}.

\begin{figure}[t]
    \centering
    \includegraphics[width=\linewidth]{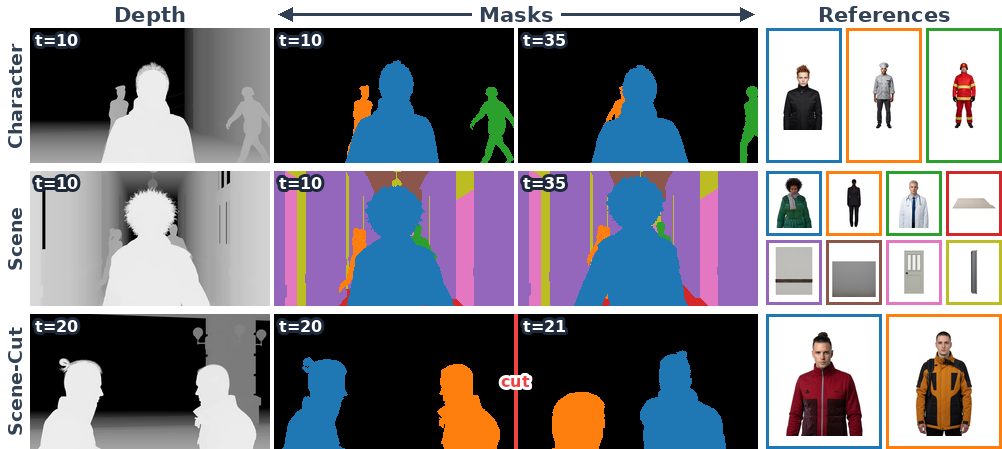}
    \caption{\textbf{RenderWeave Worlds samples.} Engine-exported depth and
    object-ID masks with per-object references (borders match mask colors).
    ``Scene'' adds environment regions; ``Scene-Cut'' cuts
    between frames 20 and 21.}
    \label{fig:rw-worlds-samples}
\end{figure}

\subsection{Training}
We train the renderer to use both conditioning paths through frame-sequence
reconstruction. Masked source-frame crops provide references that correspond
to the target appearance. To leave that appearance specified by the references,
we remove selected-object appearance from training
captions while retaining scene layout, weather, and lighting.

\paragraph{Reconstruction Loss.}
We supervise scene reconstruction with standard flow matching
$\mathcal{L}_{\mathrm{FM}}$, averaged over all latent positions and channels.
Because this scene-wide average also includes unselected regions, we add
$\mathcal{L}_{\mathrm{obj}}$ to give each selected object's reconstruction
an explicit term.
On the latent grid, the aligned mask $\widetilde{M}^{\mathrm{lat}}$ defines
object regions $\Omega_k=\{i:\widetilde{M}^{\mathrm{lat}}(i)=k\}$, with
$\mathcal{K}=\{k\in\{1,\ldots,K\}:|\Omega_k|>0\}$ containing nonempty regions.
Within these regions, we compare the prediction $\widehat{\mathbf{v}}^{(+)}_s$
under the assigned conditions with the target velocity $\mathbf{v}_s$ at
diffusion timestep $s$:
\begin{equation}
    \mathcal{L}_{\mathrm{obj}}=
    \frac{1}{|\mathcal{K}|}\sum_{k\in\mathcal{K}}
    \frac{1}{|\Omega_k|}\sum_{i\in\Omega_k}
    \left\|\widehat{\mathbf{v}}^{(+)}_{s,i}-\mathbf{v}_{s,i}\right\|^2,
    \label{eq:object-reconstruction}
\end{equation}
Here, $i$ indexes latent positions, and squared norms average over latent channels.

\paragraph{Reference Consistency Loss.}
These reconstruction terms reward matching the target but does not reinforce dependence on the reference. We
therefore compare predictions under altered reference conditions, favoring
the assigned reference inside the target.
For the same noisy latent and timestep, we evaluate three branches
$b\in\{+,-,0\}$: the assigned references ($+$), one object's reference
replaced by an incorrect one ($-$), and reference removed for all
objects ($0$). Incorrect references are hard negatives sampled from nearest
neighbors in reference-embedding space; depth and caption remain fixed.
For target $k\in\mathcal{K}$, each branch's error uses the same ground-truth
velocity within its mask:
\begin{equation}
    e_k^{(b)}=\frac{1}{|\Omega_k|}\sum_{i\in\Omega_k}
    \left\|\widehat{\mathbf{v}}^{(b)}_{s,i}-\mathbf{v}_{s,i}\right\|^2.
    \label{eq:counterfactual-error}
\end{equation}
Identity and presence losses encourage a lower reconstruction error with the
assigned reference than with an incorrect or removed reference,
respectively. With $\operatorname{sg}$ denoting stop-gradient and
$m_k=\rho\,\operatorname{sg}(e_k^{(+)})$, where $\rho$ sets the relative margin
and $\tau>0$ is the ranking temperature, we use softplus ranking:
\begin{align}
    \mathcal{L}_{\mathrm{id}}
    &=\tau\,\operatorname{softplus}\!\left(
        \frac{m_k+e_k^{(+)}-\operatorname{sg}(e_k^{(-)})}{\tau}\right),\\
    \mathcal{L}_{\mathrm{presence}}
    &=\tau\,\operatorname{softplus}\!\left(
        \frac{m_k+e_k^{(+)}-\operatorname{sg}(e_k^{(0)})}{\tau}\right).
\end{align}
These rankings encourage reference use inside the selected target. To also
discourage reference-driven changes elsewhere, the background term matches
correct and detached removed-reference predictions over
$\Omega_{\mathrm{bg}}=\{i:\widetilde{M}^{\mathrm{lat}}(i)=0\}$, which excludes
all conditioned objects:
\begin{equation}
    \mathcal{L}_{\mathrm{bg}}=
    \frac{1}{|\Omega_{\mathrm{bg}}|}\sum_{i\in\Omega_{\mathrm{bg}}}
    \left\|\widehat{\mathbf{v}}^{(+)}_{s,i}
    -\operatorname{sg}\!\left(\widehat{\mathbf{v}}^{(0)}_{s,i}\right)\right\|^2.
    \label{eq:background-consistency}
\end{equation}
We set this term to zero when the background region is empty.
These comparisons use the original frame sequence as supervision, without requiring
ground-truth sequences for alternative appearances.

\begin{table*}[t]
\centering
\providecommand{\rwscore}[2]{\makebox[0.95em][r]{#1}.\makebox[0.45em][l]{#2}}
\definecolor{rwtableblue}{HTML}{356DA8}
\scriptsize
\setlength{\tabcolsep}{0.7pt}
\renewcommand{\arraystretch}{1.12}
\arrayrulecolor{black!25}
\caption{\textbf{Reference-guided rendering across four multi-object settings.} RenderWeave achieves the highest average composite and leads all four multi-object settings in composite and object fidelity. Obj.: object fidelity; Dep.: depth; Vq.: visual quality; Pr.: VBench prompt following; Co.: geometric mean of Obj., Dep., Vq., Pr. Avg.: mean composite over the four settings. All scores are $\times100$ (higher is better); \textbf{bold} and \underline{underline} mark the best and second best.}
\label{tab:four-dataset-comparison}
\begin{tabular*}{\textwidth}{@{\extracolsep{\fill}}l@{\hspace{3pt}}*{4}{>{\raggedleft\arraybackslash}p{1.8em}}>{\columncolor{rwtableblue!10}\raggedleft\arraybackslash}p{1.8em}@{\hspace{4pt}}*{4}{>{\raggedleft\arraybackslash}p{1.8em}}>{\columncolor{rwtableblue!10}\raggedleft\arraybackslash}p{1.8em}@{\hspace{4pt}}*{4}{>{\raggedleft\arraybackslash}p{1.8em}}>{\columncolor{rwtableblue!10}\raggedleft\arraybackslash}p{1.8em}@{\hspace{4pt}}*{4}{>{\raggedleft\arraybackslash}p{1.8em}}>{\columncolor{rwtableblue!10}\raggedleft\arraybackslash}p{1.8em}@{\hspace{4pt}}>{\columncolor{rwtableblue!17}\raggedleft\arraybackslash}p{1.8em}@{}}
\toprule
Method & \multicolumn{5}{@{}c@{\hspace{4pt}}}{\begin{tabular}[c]{@{}c@{}}\textbf{SAIL-VOS}\end{tabular}} & \multicolumn{5}{@{}c@{\hspace{4pt}}}{\begin{tabular}[c]{@{}c@{}}\textbf{RW Worlds}\\(Character)\end{tabular}} & \multicolumn{5}{@{}c@{\hspace{4pt}}}{\begin{tabular}[c]{@{}c@{}}\textbf{RW Worlds}\\(Scene)\end{tabular}} & \multicolumn{5}{@{}c@{\hspace{4pt}}}{\begin{tabular}[c]{@{}c@{}}\textbf{RW Worlds}\\(Scene-Cut)\end{tabular}} & \cellcolor{rwtableblue!17}\textbf{Avg.} \\
\cmidrule(lr){2-6}\cmidrule(lr){7-11}\cmidrule(lr){12-16}\cmidrule(lr){17-21}\cmidrule(lr){22-22}
 & \makebox[1.8em][c]{\textcolor{rwtableblue}{\textbf{Obj.}}} & \makebox[1.8em][c]{Dep.} & \makebox[1.8em][c]{Vq.} & \makebox[1.8em][c]{Pr.} & \makebox[1.8em][c]{\textbf{Co.}} & \makebox[1.8em][c]{\textcolor{rwtableblue}{\textbf{Obj.}}} & \makebox[1.8em][c]{Dep.} & \makebox[1.8em][c]{Vq.} & \makebox[1.8em][c]{Pr.} & \makebox[1.8em][c]{\textbf{Co.}} & \makebox[1.8em][c]{\textcolor{rwtableblue}{\textbf{Obj.}}} & \makebox[1.8em][c]{Dep.} & \makebox[1.8em][c]{Vq.} & \makebox[1.8em][c]{Pr.} & \makebox[1.8em][c]{\textbf{Co.}} & \makebox[1.8em][c]{\textcolor{rwtableblue}{\textbf{Obj.}}} & \makebox[1.8em][c]{Dep.} & \makebox[1.8em][c]{Vq.} & \makebox[1.8em][c]{Pr.} & \makebox[1.8em][c]{\textbf{Co.}} & \makebox[1.8em][c]{\textbf{Co.}} \\
\midrule
VACE (2025)~\cite{vace} & \rwscore{23}{8} & \rwscore{91}{5} & \rwscore{45}{3} & \rwscore{16}{4} & \rwscore{35}{7} & \rwscore{15}{0} & \rwscore{72}{2} & \rwscore{43}{4} & \rwscore{11}{1} & \rwscore{26}{9} & \rwscore{15}{0} & \rwscore{76}{0} & \rwscore{49}{8} & \rwscore{12}{6} & \rwscore{29}{0} & \rwscore{15}{4} & \rwscore{63}{9} & \rwscore{44}{7} & \rwscore{13}{2} & \rwscore{27}{6} & \rwscore{29}{8} \\
ASTRA (2025)~\cite{imagedit} & \underline{\rwscore{28}{2}} & \underline{\rwscore{95}{1}} & \rwscore{62}{6} & \rwscore{22}{5} & \underline{\rwscore{44}{1}} & \rwscore{22}{6} & \rwscore{73}{9} & \rwscore{51}{0} & \rwscore{13}{9} & \rwscore{33}{0} & \rwscore{18}{2} & \rwscore{72}{7} & \rwscore{51}{2} & \rwscore{13}{9} & \rwscore{31}{1} & \rwscore{20}{8} & \rwscore{64}{2} & \rwscore{48}{7} & \underline{\rwscore{15}{4}} & \rwscore{31}{6} & \rwscore{35}{0} \\
SENORITA (2025)~\cite{senorita} & \rwscore{20}{8} & \rwscore{90}{2} & \rwscore{59}{0} & \rwscore{22}{1} & \rwscore{39}{6} & \rwscore{20}{0} & \rwscore{47}{3} & \rwscore{59}{3} & \rwscore{14}{2} & \rwscore{29}{9} & \rwscore{12}{0} & \rwscore{43}{0} & \rwscore{49}{8} & \rwscore{12}{4} & \rwscore{23}{8} & \rwscore{13}{0} & \rwscore{64}{4} & \rwscore{47}{6} & \rwscore{14}{3} & \rwscore{27}{4} & \rwscore{30}{2} \\
OmniVCus (2025)~\cite{omnivcus} & \rwscore{21}{1} & \underline{\rwscore{95}{1}} & \rwscore{61}{8} & \textbf{\rwscore{22}{9}} & \rwscore{41}{1} & \rwscore{23}{8} & \rwscore{75}{5} & \rwscore{52}{8} & \rwscore{12}{6} & \rwscore{33}{1} & \rwscore{16}{9} & \rwscore{75}{9} & \rwscore{50}{8} & \rwscore{13}{1} & \rwscore{30}{4} & \rwscore{23}{7} & \rwscore{65}{0} & \rwscore{53}{2} & \rwscore{12}{9} & \rwscore{32}{0} & \rwscore{34}{1} \\
VideoPainter (2025)~\cite{videopainter} & \rwscore{16}{6} & \rwscore{64}{0} & \rwscore{56}{4} & \rwscore{22}{1} & \rwscore{34}{0} & \rwscore{22}{6} & \rwscore{61}{4} & \rwscore{51}{5} & \rwscore{13}{9} & \rwscore{31}{6} & \rwscore{20}{8} & \rwscore{55}{1} & \rwscore{50}{8} & \rwscore{14}{5} & \rwscore{30}{3} & \rwscore{17}{3} & \rwscore{48}{6} & \rwscore{48}{6} & \underline{\rwscore{15}{4}} & \rwscore{28}{2} & \rwscore{31}{0} \\
Kiwi-Edit (2026)~\cite{kiwiedit} & \rwscore{19}{7} & \rwscore{82}{3} & \rwscore{63}{6} & \rwscore{17}{0} & \rwscore{36}{4} & \rwscore{18}{3} & \rwscore{65}{2} & \textbf{\rwscore{61}{1}} & \rwscore{10}{1} & \rwscore{29}{3} & \rwscore{16}{1} & \rwscore{51}{4} & \textbf{\rwscore{60}{5}} & \rwscore{9}{9} & \rwscore{26}{5} & \rwscore{18}{4} & \rwscore{46}{8} & \rwscore{56}{0} & \rwscore{12}{2} & \rwscore{27}{7} & \rwscore{30}{0} \\
LoomVideo (2026)~\cite{loomvideo} & \rwscore{20}{0} & \rwscore{66}{8} & \rwscore{63}{6} & \rwscore{22}{4} & \rwscore{37}{2} & \rwscore{26}{6} & \rwscore{70}{0} & \textbf{\rwscore{61}{1}} & \textbf{\rwscore{14}{7}} & \rwscore{36}{0} & \rwscore{22}{0} & \rwscore{64}{7} & \underline{\rwscore{59}{6}} & \rwscore{14}{3} & \rwscore{33}{2} & \rwscore{22}{9} & \rwscore{37}{1} & \textbf{\rwscore{59}{7}} & \rwscore{15}{2} & \rwscore{29}{6} & \rwscore{34}{0} \\
Refa\c{c}ade (2026)~\cite{refacade} & \rwscore{13}{9} & \rwscore{92}{2} & \rwscore{51}{2} & \rwscore{19}{0} & \rwscore{33}{4} & \rwscore{16}{1} & \rwscore{77}{3} & \rwscore{51}{5} & \rwscore{12}{6} & \rwscore{30}{0} & \rwscore{5}{0} & \rwscore{71}{3} & \rwscore{49}{3} & \rwscore{11}{2} & \rwscore{21}{0} & \rwscore{10}{9} & \rwscore{62}{3} & \rwscore{50}{1} & \rwscore{13}{5} & \rwscore{26}{0} & \rwscore{27}{6} \\
Qwen + VACE (2026)~\cite{qwenimage21,vace} & \rwscore{28}{1} & \rwscore{94}{7} & \rwscore{62}{2} & \rwscore{22}{0} & \rwscore{43}{7} & \rwscore{33}{2} & \underline{\rwscore{78}{9}} & \underline{\rwscore{60}{4}} & \rwscore{14}{0} & \underline{\rwscore{38}{6}} & \underline{\rwscore{30}{8}} & \rwscore{75}{8} & \rwscore{52}{9} & \rwscore{13}{3} & \underline{\rwscore{35}{8}} & \rwscore{28}{7} & \underline{\rwscore{65}{2}} & \rwscore{52}{8} & \textbf{\rwscore{16}{0}} & \underline{\rwscore{35}{4}} & \underline{\rwscore{38}{4}} \\
Editto (2026)~\cite{ditto} & \rwscore{14}{8} & \rwscore{80}{7} & \rwscore{54}{9} & \underline{\rwscore{22}{8}} & \rwscore{35}{0} & \rwscore{13}{5} & \rwscore{71}{3} & \rwscore{46}{2} & \rwscore{12}{8} & \rwscore{27}{5} & \rwscore{3}{9} & \rwscore{59}{2} & \rwscore{34}{6} & \rwscore{11}{6} & \rwscore{17}{4} & \rwscore{7}{9} & \rwscore{47}{1} & \rwscore{42}{8} & \rwscore{12}{4} & \rwscore{21}{1} & \rwscore{25}{2} \\
JoyAI-Video-Edit (2026)~\cite{joyaivideoedit} & \rwscore{22}{5} & \rwscore{83}{7} & \rwscore{50}{7} & \rwscore{21}{6} & \rwscore{37}{9} & \rwscore{28}{3} & \rwscore{70}{5} & \rwscore{50}{8} & \rwscore{13}{4} & \rwscore{34}{1} & \rwscore{17}{5} & \rwscore{69}{6} & \rwscore{49}{1} & \underline{\rwscore{14}{6}} & \rwscore{30}{5} & \rwscore{21}{3} & \rwscore{48}{8} & \rwscore{47}{6} & \rwscore{14}{5} & \rwscore{29}{1} & \rwscore{32}{9} \\
NOVA (2026)~\cite{novaedit} & \rwscore{17}{6} & \rwscore{93}{6} & \rwscore{60}{3} & \rwscore{22}{5} & \rwscore{38}{7} & \rwscore{23}{3} & \rwscore{77}{7} & \rwscore{51}{0} & \rwscore{14}{2} & \rwscore{33}{8} & \rwscore{19}{3} & \rwscore{76}{8} & \rwscore{49}{8} & \underline{\rwscore{14}{6}} & \rwscore{32}{2} & \rwscore{20}{3} & \rwscore{60}{9} & \rwscore{48}{6} & \rwscore{14}{8} & \rwscore{30}{7} & \rwscore{33}{9} \\
StreamEdit (2026)~\cite{streamedit} & \rwscore{17}{5} & \rwscore{93}{9} & \rwscore{62}{2} & \rwscore{22}{6} & \rwscore{39}{0} & \rwscore{22}{5} & \rwscore{78}{1} & \rwscore{52}{0} & \underline{\rwscore{14}{6}} & \rwscore{34}{0} & \rwscore{16}{0} & \underline{\rwscore{77}{6}} & \rwscore{50}{7} & \textbf{\rwscore{15}{1}} & \rwscore{31}{2} & \rwscore{16}{9} & \rwscore{63}{8} & \rwscore{49}{2} & \rwscore{14}{8} & \rwscore{29}{8} & \rwscore{33}{5} \\
VINCIE-NExT (2026)~\cite{vincienext} & \rwscore{17}{8} & \rwscore{89}{8} & \rwscore{58}{2} & \underline{\rwscore{22}{8}} & \rwscore{38}{2} & \rwscore{27}{1} & \rwscore{67}{4} & \rwscore{48}{1} & \underline{\rwscore{14}{6}} & \rwscore{33}{7} & \rwscore{20}{6} & \rwscore{67}{2} & \rwscore{47}{2} & \underline{\rwscore{14}{6}} & \rwscore{31}{3} & \rwscore{22}{0} & \rwscore{56}{9} & \rwscore{46}{1} & \rwscore{14}{8} & \rwscore{30}{4} & \rwscore{33}{4} \\
UniVideo (2026)~\cite{univideo} & \rwscore{25}{9} & \rwscore{75}{0} & \underline{\rwscore{63}{9}} & \rwscore{20}{8} & \rwscore{40}{1} & \underline{\rwscore{36}{0}} & \rwscore{67}{2} & \rwscore{55}{8} & \rwscore{12}{6} & \rwscore{36}{1} & \rwscore{25}{8} & \rwscore{67}{8} & \rwscore{56}{4} & \rwscore{12}{5} & \rwscore{33}{3} & \underline{\rwscore{33}{1}} & \rwscore{42}{1} & \rwscore{55}{3} & \rwscore{9}{2} & \rwscore{29}{0} & \rwscore{34}{6} \\
\midrule
\rowcolor{rwtableblue!17}\textbf{Ours} & \textbf{\rwscore{49}{3}} & \textbf{\rwscore{96}{1}} & \textbf{\rwscore{64}{8}} & \rwscore{21}{7} & \textbf{\rwscore{50}{8}} & \textbf{\rwscore{53}{7}} & \textbf{\rwscore{79}{5}} & \rwscore{59}{1} & \rwscore{14}{2} & \textbf{\rwscore{43}{5}} & \textbf{\rwscore{40}{6}} & \textbf{\rwscore{79}{2}} & \rwscore{57}{9} & \rwscore{13}{6} & \textbf{\rwscore{39}{9}} & \textbf{\rwscore{52}{1}} & \textbf{\rwscore{70}{1}} & \underline{\rwscore{57}{8}} & \rwscore{14}{6} & \textbf{\rwscore{41}{9}} & \textbf{\rwscore{44}{0}} \\
\bottomrule
\end{tabular*}
\arrayrulecolor{black}
\end{table*}

\paragraph{Training Objective.}
Alongside reconstruction and reference consistency, we adopt
VideoREPA's~\cite{videorepa} feature regularization $\mathcal{L}_{\mathrm{feat}}$:
a trainable projector $\phi$ aligns intermediate features' pairwise cosine
relations within and across frames with those of a frozen spatiotemporal
encoder~\cite{vjepa2}.
The complete objective is
\begin{equation}
    \begin{aligned}
    \mathcal{L}={}&\mathcal{L}_{\mathrm{FM}}
        +\lambda_{\mathrm{obj}}\mathcal{L}_{\mathrm{obj}}
        +\lambda_{\mathrm{feat}}\mathcal{L}_{\mathrm{feat}}\\
        &+\lambda_{\mathrm{id}}\mathcal{L}_{\mathrm{id}}
        +\lambda_{\mathrm{presence}}\mathcal{L}_{\mathrm{presence}}
        +\lambda_{\mathrm{bg}}\mathcal{L}_{\mathrm{bg}},
    \end{aligned}
    \label{eq:training-objective}
\end{equation}
where $\lambda$ terms are loss coefficients. More details are in
the supplement.

\section{Experiments}
\label{sec:experiments}

\subsection{Experimental Setup}
\paragraph{Training Data.}
We train on DITTO~\cite{ditto} and pair each clip with depth, object-ID
masks, and source-frame appearance references. Training-data filtering
and sample selection are detailed in the supplement.

\paragraph{Public Benchmarks.}
We use SAIL-VOS~\cite{sailvos}, with 150 clips, to evaluate multi-object
conditioning using estimated depth and its original instance mask annotations.
Unlike the source-frame crops used
for training, evaluation references are generated from those crops with
Qwen-Edit to neutralize shading and pose. Sanitized scene captions retain
lighting, weather, and scene context while removing selected-object appearance cues;
preparation details are in the supplement.
Additional MultiCam~\cite{recammaster} results are also available in the supplement.

\paragraph{RenderWeave Worlds.}
Public benchmarks only approximate the game setting: their depth is
estimated, and few scenes assign separate references to many objects. A game
engine, by contrast, knows its geometry and objects exactly. We therefore
introduce \emph{RenderWeave Worlds} (RW Worlds), built in Unreal Engine with
Fab assets, where animated multi-object scenes are captured with aligned RGB,
depth, and object-instance IDs, and each object comes with its own reference
image. Since the buffers come directly from the engine rather than from
estimators, object masks align exactly with depth, including at occlusions.
RW Worlds is organized as three settings (samples in
\cref{fig:rw-worlds-samples}), each probing a different question for the
renderer:
\begin{itemize}[leftmargin=*,itemsep=0pt,topsep=2pt]
\item \textbf{Character} (234 clips): \emph{can each character keep its own
appearance?} Every character in the scene receives a separate reference and
must follow it as characters move and occlude one another, without
appearance leaking between them.
\item \textbf{Scene} (234 clips): \emph{can the whole scene be conditioned at
once?} References extend from characters to the environment, whose actors are
grouped into semantic regions such as furniture and architectural surfaces.
\item \textbf{Scene-Cut} (113 clips): \emph{do assignments survive a
cut?} Abrupt camera cuts, with moving and fixed cameras, each isolate a
different failure mode. A focal-length change with a mirrored second shot
(50 clips) alters object scale and screen position. A cut to a new viewpoint
preserves (22) or reverses (20) the objects' left-right order, so appearance
must follow object identity rather than position. In the remaining 21,
a new object enters view after the cut and must follow its own reference.
\end{itemize}
Further dataset details are provided in the supplement.

\paragraph{Implementation Details.}
Our method builds on Wan2.1-VACE-1.3B~\cite{wan,vace}, using 256 spatial
reference tokens from a frozen SigLIP2 encoder~\cite{siglip2} before the pooling layer.
We optimize object-routed attention, the feature projector, and VACE's control
branch, with rank-512 LoRA~\cite{lora} on the backbone's attention and
feed-forward projections. The pretrained backbone weights, text encoder,
and VAE remain frozen. Training uses 30k quality-filtered DITTO samples in two stages: the model
first learns reference conditioning on short nine-frame $640\times480$ clips,
then is fine-tuned on longer 41-frame $1280\times720$ clips. Complete schedules, loss settings, and augmentation
are in the supplement.

\begin{figure}[t]
    \centering
    \includegraphics[width=\linewidth]{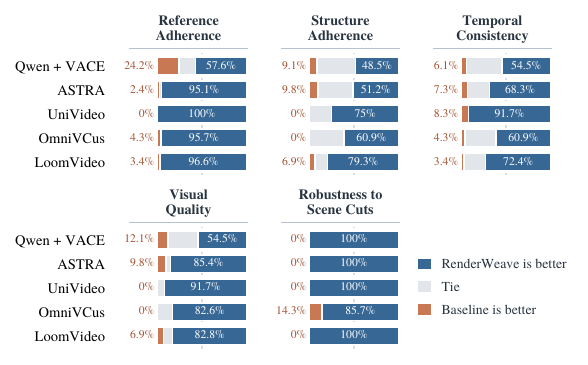}
\caption{\textbf{User study results.} Against each of the five strongest
\cref{tab:four-dataset-comparison} baselines, RenderWeave receives more wins
than losses in user preferences on all five criteria.}
    \label{fig:user-study}
\end{figure}

\subsection{Baselines}
We compare with depth-conditioned generators and RGB video editors
(\cref{tab:four-dataset-comparison}). VACE~\cite{vace} and
OmniVCus~\cite{omnivcus} receive depth directly. Editors such as
ASTRA~\cite{imagedit}, LoomVideo~\cite{loomvideo}, and
Refa\c{c}ade~\cite{refacade} require RGB input, so we provide a common source
constructed with a Qwen-Image 2.1 keyframe~\cite{qwenimage21} followed by
depth-conditioned VACE synthesis. Each editor then applies its native
appearance-editing procedure. Qwen-Image + VACE is also evaluated separately,
using reference-guided keyframe editing before synthesis. Multi-object
references are supplied jointly where supported; single-object editors run
iteratively, one object per pass. See the supplement for more details
on each method.

\subsection{Evaluation Protocol}
\label{sec:evaluation-protocol}
We evaluate reference adherence, scene appearance, and structural consistency
alongside prompt following. We use Qwen3.8-27B as a judge, following its use in
prior work~\cite{stateworldmodels}; further our user-study results show its object scores agree
with 93.4\% of human judgments (see supplement). We pair the judge's scores with
VBench~\cite{vbench} and depth-based evaluation.
\emph{Object fidelity} assesses agreement with the assigned reference appearance
using the judge's scores, while \emph{visual quality} averages its quality score
with VBench aesthetic and imaging quality.
\emph{Depth} measures agreement between depth estimated from the output
RGB sequence by DepthCrafter~\cite{depthcrafter} and the input depth condition.
\emph{Prompt following} uses VBench overall consistency to measure video-text alignment.
The \emph{composite score} is the geometric mean of these four metrics,
thus a good generation must score well on all of them
(see scoring and aggregation details in the supplement).

\begin{figure*}[t]
    \centering
    \includegraphics[width=\textwidth]{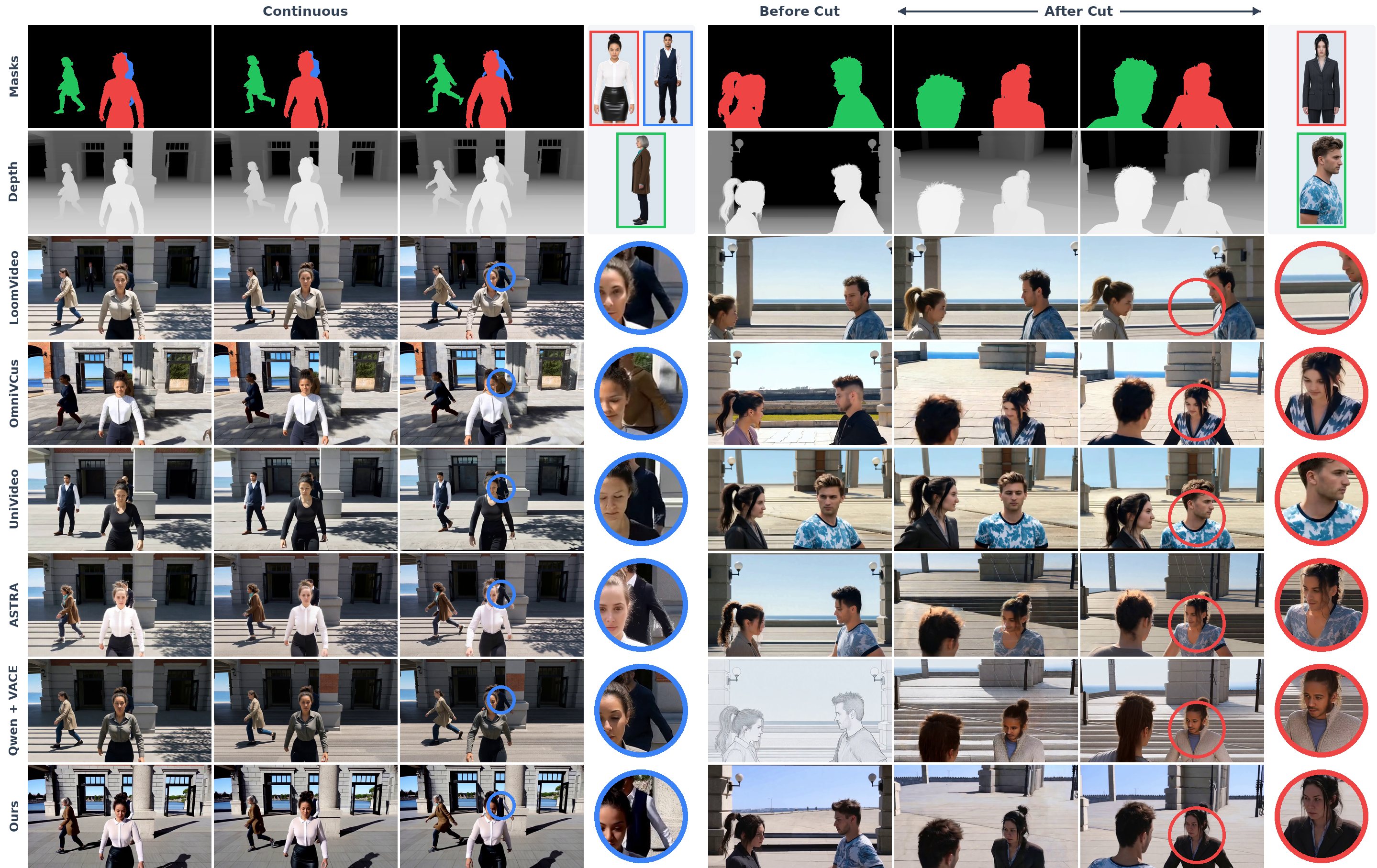}
    \caption{\textbf{Multi-object reference fidelity across scenes.}
    Left: RenderWeave more faithfully reproduces each character's assigned
    appearance, down to the small rear character's vest and sleeves.
    Right: after a cut, the characters swap screen positions; baselines often
    reassign appearances by position, whereas RenderWeave follows object IDs.}
    \label{fig:qualitative-engine-six-frames}
\end{figure*}

\subsection{Results}
\paragraph{Main Comparison.}
\cref{tab:four-dataset-comparison} compares four multi-object settings:
SAIL-VOS and RenderWeave Worlds Character, Scene, and Scene-Cut.
RenderWeave achieves the highest average composite (44.0) and leads each
setting in composite and object fidelity, from SAIL-VOS to all
three RenderWeave Worlds settings.
A blinded pairwise user study confirms these trends against the five baselines
with the highest average composite: reviewers compared outputs for the same
scene and references on reference following, structure adherence, temporal
consistency, overall visual quality, and robustness to scene cuts. RenderWeave
receives more wins than losses against every baseline on all five criteria, as shown in \cref{fig:user-study}.
The supplement details the study design.

\cref{fig:qualitative-engine-six-frames} shows what the above scores look like in
practice. In the left scene, the small character at the back (blue mask) is assigned a
vest over a white shirt. Baselines miss this reference in different ways: OmniVCus borrows another character's brown coat, UniVideo moves
the vest onto the left character (green mask), and LoomVideo, ASTRA, and Qwen-Image + VACE settle for
a dark jacket. RenderWeave reproduces the vest and white sleeves while keeping
the other two characters intact. In the right Scene-Cut clip, the two characters swap
positions after the cut. LoomVideo, OmniVCus, ASTRA, and UniVideo let appearance stay
behind with the screen position: the woman (red mask) inherits the man's
patterned shirt, or the man reappears in her place. RenderWeave
follows object IDs and keeps her assigned blazer, illustrating its robustness to
camera cuts; raters likewise prefer RenderWeave across cuts in the majority of
comparisons (\cref{fig:user-study}). See the supplement for more examples.

\begin{figure}[b]
    \centering
    \includegraphics[width=\linewidth]{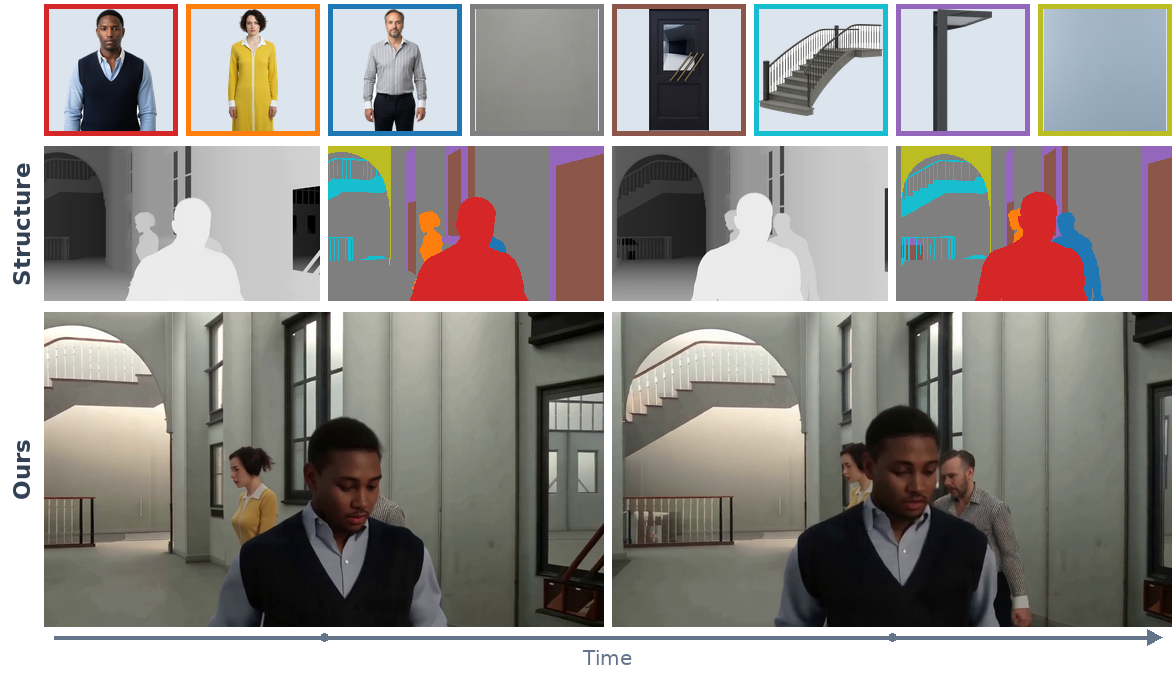}
    \caption{\textbf{Dense scene-wide reference conditioning.}
    On RenderWeave Worlds (Scene), eight references jointly guide characters
    and architectural surfaces under engine-exported depth and object-ID masks.
    Reference borders match the mask colors.}
    \label{fig:engine-semantic-dense}
\end{figure}

\paragraph{Generalization to Engine-Native Buffers.}
\label{sec:engine-native-generalization}
Trained on estimated depth and masks, RenderWeave transfers to engine buffers,
achieving the highest composite on Character (43.5) and Scene-Cut (41.9).
This lead extends beyond characters to dense conditioning of the environment
on Scene (39.9). \cref{fig:engine-semantic-dense} shows a
Scene clip in which a single pass is conditioned on eight references: three
characters and architectural elements such as the door and staircase. RenderWeave renders each character in its assigned outfit,
including the striped shirt of the character who emerges from behind the
foreground figure, while the architectural components follow their own references
(more results in the supplement).

\subsection{Ablation Studies}
We examine how reference representation, complementary conditioning, and
training affect appearance fidelity. \cref{tab:ablation-results} averages
results across the four multi-object settings; detailed configurations and
dataset breakdowns are in the supplement.

\begin{table}[!t]
\centering
\fontsize{8}{9}\selectfont
\setlength{\tabcolsep}{1.2pt}
\renewcommand{\arraystretch}{0.96}
\caption{\textbf{Reference conditioning and training ablations.} Spatial, object-routed retrieval, canvas guidance, and reference consistency training each contribute to object fidelity. Row groups: component removals (Comp.), reference controls (Ref.), capacity (Cap.), and training (Train.). Metrics follow \cref{tab:four-dataset-comparison}; each score averages the four settings, and Co. is the mean of per-setting composite scores. \textbf{Bold} and \underline{underline} mark the best and second best. Further details are provided in the supplement.}
\label{tab:ablation-results}
\begin{tabular}{@{}clrrrrr@{}}
\toprule
 & Variant & Obj. & Dep. & Vq. & Pr. & Co. \\
\midrule
\multirow{3}{*}{\rotatebox{90}{\scriptsize\textit{Comp.}}} & w/o canvas & 43.2 & 81.3 & 59.1 & 16.0 & 42.5 \\
 & w/o reference consistency & 38.6 & 80.8 & 57.3 & 15.6 & 40.7 \\
 & w/o positional binding & 40.8 & 80.4 & 54.0 & 15.1 & 40.1 \\
\midrule
\multirow{6}{*}{\rotatebox{90}{\scriptsize\textit{Ref.}}} & Canvas only & 14.7 & 80.9 & 56.3 & 16.3 & 32.2 \\
 & Routed pooled reference & 23.6 & 81.1 & 57.4 & 15.3 & 35.7 \\
 & VAE reference features & 5.3 & 78.7 & 47.7 & 15.5 & 23.4 \\
 & CLIP reference features & 39.6 & 81.4 & \underline{59.9} & 16.0 & 41.7 \\
 & DINOv3 reference features & 41.7 & 81.1 & 59.5 & 16.0 & 42.2 \\
 & Shared attention & 25.0 & \underline{81.6} & \textbf{60.0} & \underline{16.4} & 37.5 \\
\midrule
\multirow{2}{*}{\rotatebox{90}{\scriptsize\textit{Cap.}}} & LoRA rank 128 & 41.6 & 80.3 & 58.2 & 15.6 & 41.5 \\
 & 128 reference tokens & 33.5 & \textbf{81.7} & 58.3 & \textbf{16.6} & 40.2 \\
\midrule
\multirow{3}{*}{\rotatebox{90}{\scriptsize\textit{Train.}}} & w/o mismatched-reference loss & \underline{44.3} & 81.1 & 59.0 & 15.9 & \underline{42.6} \\
 & Object-routed attention only & 29.5 & 79.5 & 53.4 & 15.8 & 37.3 \\
 & Unsanitized captions & 27.5 & 79.8 & 52.5 & 15.3 & 36.3 \\
\midrule
 & \textbf{Ours} & \textbf{48.9} & 81.2 & \underline{59.9} & 16.0 & \textbf{44.0} \\
\bottomrule
\end{tabular}
\end{table}

\paragraph{Spatial Reference Retrieval.}
Pooling each reference into one embedding discards local detail and
reduces object fidelity from 48.9 to 23.6. Without routing, every object
attends to all references, reducing object fidelity to 25.0; without positional binding,
retrieval within each reference loses spatial guidance, reducing it to 40.8. Reducing the reference representation to
128 tokens yields 33.5, further favoring the selected spatial representation.
VAE, CLIP, and DINOv3 reference features reach only 5.3, 39.6, and 41.7,
respectively.

\paragraph{Complementary Canvas Guidance.}
With routed attention retained, removing the canvas reduces object fidelity
from 48.9 to 43.2. Canvas-only conditioning, which removes routed attention,
yields 14.7. The full model thus outperforms either path alone, supporting
image-content guidance as a complement to routed feature retrieval.

\paragraph{Reference-Dependent Training.}
Without reference consistency training, object fidelity falls from 48.9 to
38.6. Removing only the mismatched-reference comparison retains the
removed-reference comparison and yields 44.3. Keeping appearance descriptions
in captions yields 27.5, supporting sanitization that leaves object appearance
specified by references. Training only routed attention, with VACE frozen
and backbone LoRA disabled, yields composite 37.3 vs. 44.0,
suggesting that routed attention alone lacks sufficient capacity;
reducing LoRA rank to 128 yields composite 41.5.

\subsection{Adherence to Scene Appearance}
\label{sec:applications}
\label{sec:global-scene-appearance-control}

\begin{figure}[t]
    \centering
    \includegraphics[width=\linewidth]{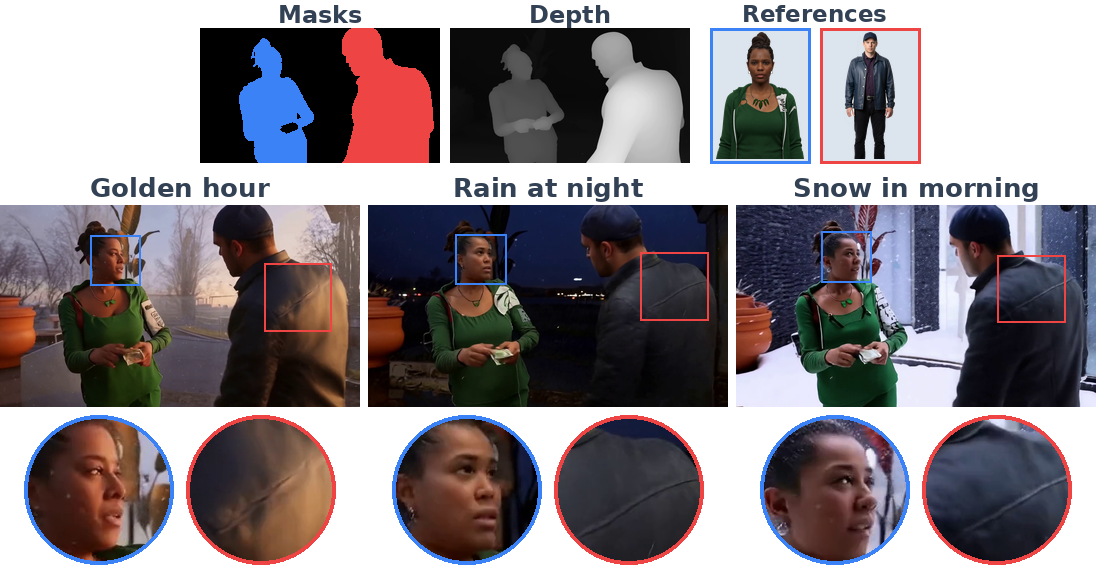}
    \caption{\textbf{References meet scene conditions.} With references,
    masks, and depth fixed, RenderWeave renders the assigned outfits under
    prompted golden-hour light, night rain, and morning snow. Enlarged insets
    show how the referenced appearances adapt to scene lighting and conditions,
    on the woman's face (blue) and the man's jacket (red).}
    \label{fig:scene-appearance-lighting}
\end{figure}

Rendered objects should follow their references while still belonging to
the scene around them. In RenderWeave, scene lighting and atmosphere are
provided through the prompt.
With references fixed, we vary the prompted lighting and weather.
As shown in \cref{fig:scene-appearance-lighting}, the woman's face and the
man's leather jacket take on warm highlights at golden hour,
dim cool tones in night rain, and bright diffuse light in morning snow, with
snowflakes settling in her hair, demonstrating that RenderWeave
combines reference guidance with scene conditions absent from the
references. More examples can be found in the supplement.

\begin{figure}[!t]
    \centering
    \includegraphics[width=\linewidth]{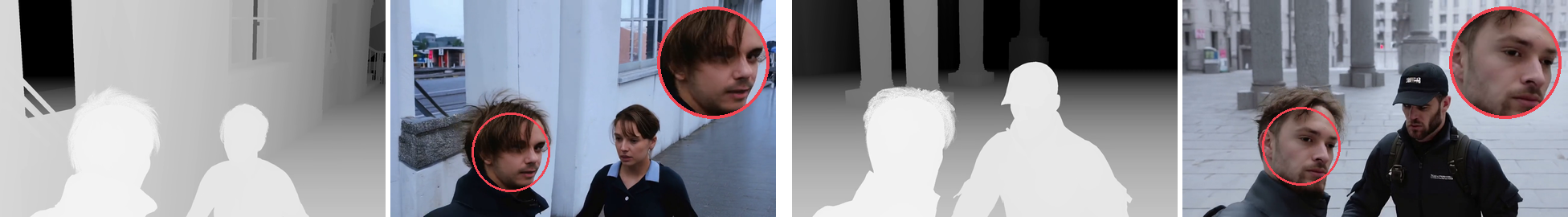}
    \caption{\textbf{Failure examples.} Depth alone can leave fine details ambiguous, such as facial structure, which can occasionally produce unnatural faces; additional engine buffers could help.}
    \label{fig:face-depth-failures}
\end{figure}

\section{Conclusion and Limitations}
\label{sec:conclusion}

RenderWeave combines routed attention, canvas guidance, and reference
consistency training to jointly render objects, each with its own reference,
under engine structure. We introduce RenderWeave Worlds,
pairing Unreal Engine depth and object-ID buffers with \emph{Character},
\emph{Scene}, and \emph{Scene-Cut} settings that evaluate multi-object appearance,
dense scene conditioning, and appearance consistency across cuts. Across four multi-object
settings, RenderWeave achieves the highest average composite score and the highest
object fidelity in all four multi-object settings. Reference changes and
scene-prompt variations illustrate selective object control integrated with scene-wide
conditions.

Several limitations point to future work. Single-view references can leave
unseen sides underspecified, and depth alone can leave fine details
ambiguous, where additional engine buffers could help; for example, faces can
occasionally look unnatural (\cref{fig:face-depth-failures}), and identity
preservation could be further improved. RenderWeave also renders offline, requiring multiple denoising steps that
increase runtime
(see the supplement). Step distillation and streaming generation are
natural next steps; because object routing and canvas guidance act on
per-token reference associations rather than on temporal attention, we
expect our designs to apply in those settings as well. We hope RenderWeave and RenderWeave Worlds
support future research toward texture-free games.

{
    \small
    \bibliographystyle{ieeenat_fullname}
    \bibliography{main}
}

\end{document}